\documentclass[letterpaper, 10 pt, journal, twoside]{IEEEtran}

\IEEEoverridecommandlockouts                              

\usepackage[dvipdfmx]{graphicx}
\usepackage{amsmath}
\graphicspath{
	{./IMG/}
	{./IMG/PDF}
	{./IMG/EPS}
	{./IMG/PDF/module}
}
\usepackage{bm}
\usepackage{layouts}
\usepackage[super]{nth}
\usepackage{color}
\usepackage{upgreek}
\usepackage{float}
\usepackage{stfloats}
\usepackage{balance}
\usepackage{cite}

\def \be {\begin{equation}}
	\def \ee {\end{equation}}

\title{
	Metamorphic Tensegrity Robot with Large Deformation and Variable Stiffness Capabilities
}

\author{Ryota Kobayashi$^1$ and Koichi Suzumori$^1$
	\thanks{This work was supported by JSPS International Joint Research Program (JRPs). Number: JPJSJRP20221502; JSPS KAKENHI Grant Number JP24KJ1096, and by JSPS Overseas Challenge Program for Young Researchers for Ryota Kobayashi. (Corresponding author: Ryota Kobayashi.)}
	\thanks{$^{1}$Ryota Kobayashi and Koichi Suzumori are with the Department of Mechanical Engineering, Institute of Science Tokyo, 2-12-1 Ookayama, Meguro-ku, Tokyo 152-8550, Japan {\tt\footnotesize  ryota70th@gmail.com}.}%
}

\begin{document}
	
	\maketitle
	
	\begin{abstract}
		Tensegrity structures offer exceptional volume to weight efficiency; however, achieving large scale structural deformation while maintaining structural stability and controllable stiffness remains a significant challenge. This research proposes a metamorphic tensegrity structure capable of autonomous deployment, substantial shape morphing, and active stiffness modulation. The system integrates pneumatically extensible cylinders with newly developed stretchable McKibben muscles. By utilizing a composite thread configuration, these muscles maintain their ability to contract and vary structural stiffness even when pre stretched to significant elongation. We implement a computational framework based on evolutionary algorithms to optimize actuator combinations for diverse tasks. Experimental results demonstrate that the structure can effectively transition between a compliant mobile robot, capable of rolling and inchworm like locomotion, and a stable configuration for applications such as temporary bridge support.
	\end{abstract}
	
	
	\section{Introduction}
	Tensegrity structures consist of rigid bars that withstand compression and cables that withstand tension. Components are situated exclusively in regions that support the axial forces necessary to maintain the geometry, representing the minimum configuration required to realize a three-dimensional structure. Consequently, these structures can occupy a substantial volume with extremely lightweight members compared to conventional structures \cite{tensegrity_review}. Due to these advantages, tensegrity has traditionally been widely adopted in fields such as architecture and art. Furthermore, tensegrity structures possess unique mechanical properties, including shock absorption \cite{tensegrity_collision}, variable stiffness \cite{variable2}, and inherent compliance, which has facilitated their integration into robotics.\par 	
	In robotics, research has focused on self-deployment, locomotion, and tensegrity-based manipulators to address assembly complexity and enhance mobility. There are two primary methods for actuating tensegrity structures: 1) altering the length of the rigid rods, and 2) altering the length of the cables. For instance, several designs utilize pneumatic cylinders or inflatable structures as active rods to enable folding and unfolding \cite{deploy2,deploy1} or changing posture \cite{mirats2011, jeong2024}. While these strut-driven structures achieve substantial shape changes, their limited degrees of freedom pose significant challenges for applications in mobile robotics, and they often lack the capability to actively modulate overall structural stiffness.	On the other hand, cable-driven tensegrity robots have been extensively explored, including NASA's SuperBallBot \cite{nasa1,nasa2,lipson,Huang,will}, artificial muscle-driven structures \cite{hirai_tensegrity, Jan, ryota1, ryota2, ryota3}, pneumatic cylinders acting as tensile members \cite{ikemoto,kim_rolling}, and membrane actuators \cite{baines2020rolling}. In most tensegrity configurations, the number of cables exceeds the number of struts; thus, cable-driven systems offer higher design degrees of freedom compared to strut-driven systems. Consequently, cable-driven mechanisms are frequently employed for mobile robots or manipulators that require complex maneuvers.\par 
	Among various cable-driven approaches, previous studies have successfully utilized McKibben muscles; they can be used to locally stiffen cables, and also to reduce their lengths to generate locomotion or manipulation \cite{hirai_tensegrity, Jan, ryota1, ryota2, ryota3}. However, these actuators possess inherent limitations: their high stiffness reduces structural compliance, and their limited length reduction constrains the range of structural deformation.\par 	
	Here we describe a novel type of McKibben actuator, which integrates an elastic component to enable selective stiffening, actuation, and compliance of the cables. We also show that by coupling these artificial muscles with pneumatically extensible rods, the tensegrity structure can not only completely fold and unfold, but also actively deform in multiple directions to achieve different shapes. We validate the new tensegrity design, which we call Metamorphic Tensegrity, by showing active deformation and locomotion of a single metamorphic tensegrity module and of a chain of multiple metamorphic modules.
	\section{New McKibben actuator design and characterization}
	\label{muscle_section}
	
	\begin{figure*}[t!]
		\begin{center}
			\includegraphics[scale = 1]{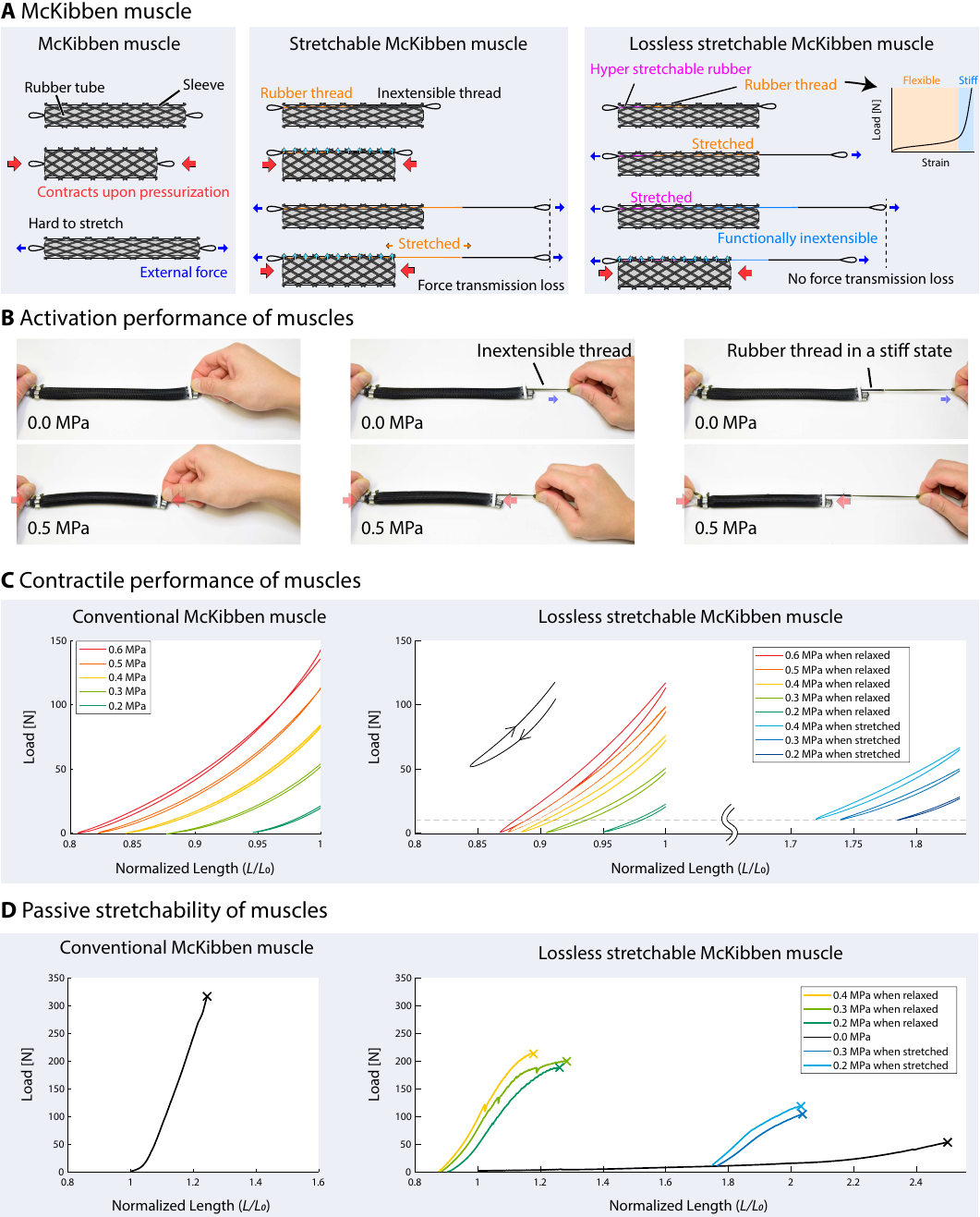}
			\caption{Design and characterization of the proposed artificial muscle. (A) Comparison of conventional McKibben muscle, prior stretchable muscle \cite{stretchable_muscle}, and proposed designs. (B) Activation performance, comparing the unpressurized state (top row) and the pressurized state (bottom row). From left to right: activation in the relaxed state, in an elongated state where the sleeve grips the inextensible thread, and in an elongated state where the sleeve grips the fully stretched rubber thread. (C) Contractile force versus normalized length ($L/L_0$). (D) Passive load-displacement curves showing the extended stretchable range.}
			\label{muscle}
		\end{center}
	\end{figure*}
	
	\subsection{Passive Extensibility of Pneumatic Artificial Muscles}
	Metamorphic tensegrity consists of pneumatic artificial muscles and pneumatic cylinders. Conventional McKibben muscles can contract by approximately 20\% upon pressurization, but they lack passive extensibility under external forces (Fig.~\ref{muscle}A, left). If McKibben muscles with insufficient passive extensibility are used for all tensile members \cite{hirai_tensegrity}, the overall structural compliance is limited, making it challenging to achieve large deformations.\par
	To address this, we developed an artificial muscle that possesses passive extensibility when unpressurized \cite{stretchable_muscle}. This artificial muscle consists of a conventional McKibben muscle (rubber tube and sleeve) with an additional partially elastic thread (Fig.~\ref{muscle}A, center). The thread consists of an elastic portion and a non-stretchable portion, inserted between the sleeve and the rubber tube. Only the left end of the thread is fixed to the sleeve and tube. When unpressurized, it exhibits passive extensibility as the elastic portion is stretched. Upon pressurization, the internal rubber tube expands, pressing the thread against the sleeve and locking it via frictional force. Immediately after locking, it contracts in a manner similar to a conventional McKibben muscle.\par
	
	However, the configuration shown in Fig.~\ref{muscle}A (center) poses a problem when the actuator is driven while the elastic thread is already pre-stretched by an external force. If pressurized in an unstretched state, the right end of the sleeve securely grips the non-stretchable portion of the thread, enabling the entire muscle to contract effectively. 
	In contrast, if pressurized while the muscle is extended, the sleeve inevitably grips the elastic portion of the thread. In this case, even as the sleeve attempts to contract, its force is primarily absorbed by the deformation (further elongation) of the compliant elastic thread rather than being transmitted to the muscle's endpoints. Consequently, the overall length of the artificial muscle fails to contract significantly, resulting in a loss of force transmission. Furthermore, the overall structural stiffness remains low because it is limited by the low spring constant of the elastic thread, preventing the tensegrity from achieving substantial variable stiffness.\par
	
	\subsection{Configuration of Artificial Muscles Actuatable at Arbitrary Lengths}
	Therefore, this study proposes a new artificial muscle configuration capable of contracting and varying stiffness even when pre-stretched to an arbitrary length. The proposed configuration is shown in Fig.~\ref{muscle}A (right). It features an additional thread added to a standard McKibben muscle. The primary difference from Fig.~\ref{muscle}A (center) is that the elastic portion of the added thread consists of two types of elastic materials. The added thread comprises three elements: rubber with a spring constant $k_1$, a rubber thread with a spring constant $k_2$, and a non-elastic thread. The spring constant $k_1$ is significantly larger than $k_2$. The $k_1$ rubber can be stretched to approximately 5.5 times its initial length, while the $k_2$ rubber thread is fiber-covered and can be stretched to approximately 2.5 times its length. These rubbers reach a limit beyond which they cannot be extended further. For clarity, this paper refers to the $k_1$ rubber as ``hyper stretchable rubber'' and the $k_2$ rubber as ``rubber thread.'' The hyper stretchable rubber, rubber thread, and inextensible thread are connected in series and inserted between the rubber tube and sleeve of the McKibben muscle, with the left end of the hyper stretchable rubber fixed to the ends of the artificial muscle.\par
	When stretching this composite thread with an external force, the rubber thread with the lower spring constant $k_2$ reaches its limit first, followed by the hyper stretchable rubber. In Fig.~\ref{muscle}A (right), the conventional rubber thread is shown in orange, and the fully stretched state is shown in blue. Once fully stretched, the rubber thread can no longer extend and behaves as an inextensible thread. If the portion of the thread gripped by the sleeve is either the inextensible thread or the fully stretched rubber thread, the artificial muscle can transmit contractile force and achieve high stiffness upon pressurization (Fig.~\ref{muscle}A, bottom right).\par
	
	\subsection{Artificial Muscle Design}
	To enable variable stiffness at any extended length, parameters must be determined such that the sleeve always grips either the inextensible thread or the fully stretched rubber thread at any state of extension. Let $F_2$ be the external force at which the rubber thread is fully stretched and $\upvarepsilon_\mathrm{max,2}$ be the corresponding strain rate. The following relationship holds:
	\begin{equation}
		F_2 = f_2(\upvarepsilon_\mathrm{max,2}),
	\end{equation}
	where $f_2$ is the load function for the rubber thread relative to strain. The point where the rubber thread is fully stretched is the point where the slope increases in the load-displacement diagram.\par
	If the external force is less than $F_2$, the rubber thread is not fully stretched; thus, the sleeve must grip the inextensible thread portion instead. Therefore, the rubber thread must remain within the sleeve when the force $F_2$ is applied. This condition is expressed as follows:
	\begin{equation}
		(1+f_1^{-1}(F_2))\ell_\mathrm{rubber1}+(1+\upvarepsilon_\mathrm{max,2})\ell_\mathrm{rubber2}<\ell_\mathrm{sleeve}.\label{req1}
	\end{equation}
	
	Similarly, the hyper-stretchable rubber must remain within the sleeve even when it is fully extended. Therefore, the following relationship must be satisfied:
	\begin{equation}
		(1+\upvarepsilon_\mathrm{max,1})\ell_\mathrm{rubber1}<\ell_\mathrm{sleeve}.\label{req12}
	\end{equation}
	\par
	The second critical factor in designing this muscle is the maximum extension ratio. Similar to the rubber thread, let $\upvarepsilon_\mathrm{max,1}$ be the maximum strain rate of the hyper stretchable rubber and $\upvarepsilon_\mathrm{max,muscle}$ be the maximum strain rate of the artificial muscle. Then:
	\begin{equation}
		\upvarepsilon_\mathrm{max,muscle}\ell_\mathrm{muscle} = \upvarepsilon_\mathrm{max,1}\ell_\mathrm{rubber1}+\upvarepsilon_\mathrm{max,2}\ell_\mathrm{rubber2}.\label{req2}
	\end{equation}
	The lengths $\ell_\mathrm{rubber1}$ and $\ell_\mathrm{rubber2}$ should be determined such that the extension length calculated from Eq.~(\ref{req2}) exceeds the extension required for the robot design.\par
	The third factor is whether each material can support the load applied to the artificial muscle. When the muscle grips the inextensible thread to contract, the thread's capability to support the load must be considered. When stretched and gripping the rubber thread, both the inextensible thread and the rubber thread must support the load. The robot should be designed so that the load does not exceed the breaking strength of these components.\par
	Based on these three points, the parameters for the artificial muscle were determined. In this study, the hyper stretchable rubber must be significantly stiffer (less compliant) than the rubber thread but still capable of supporting loads. We used two natural rubber tubes (OD 3.2~mm, ID 1.8~mm) for the hyper stretchable rubber, which are relatively stiff but have high maximum strain (approximately 5.5 times its initial length). For the rubber thread, we utilized four natural rubber threads (1~mm diameter), which have extremely high compliance but can support loads due to their fiber covering. A single 1~mm thread can support approximately 25~N, meaning four strands can support approximately 100~N. The force $F_2$ required to fully stretch the rubber thread was 2.0~N, with a maximum strain $\upvarepsilon_\mathrm{max,2}$ of 1.4. At this point, the strain of the hyper stretchable rubber $f_1^{-1}(F_2)$ was 0.5. For a tensegrity with diverse deformations, the artificial muscles require an extension capability up to 2.2 times the original length. The maximum extension ratio $\upvarepsilon_\mathrm{max,1}$ of the hyper stretchable rubber is approximately 4.5. The sleeve length $\ell_\mathrm{muscle}$ was set to 200~mm.\par
	By substituting these variables into Eqs.~(\ref{req1})-(\ref{req2}) and solving the simultaneous equations, we obtained the required ranges for $\ell_\mathrm{rubber1}$ and $\ell_\mathrm{rubber2}$. Accordingly, we set the length of the hyper stretchable rubber to 35~mm and the rubber thread to 60~mm.\par
	Consider the maximum extension ratio of the artificial muscle configuration in \cite{stretchable_muscle} (Fig.~\ref{muscle}A, center). To allow contraction at any length, the rubber thread must always remain within the sleeve. Using rubber with a maximum strain of 4.5, the rubber must stay within the sleeve even when fully stretched. This requires a natural length of approximately 35~mm. With an inextensible thread length of 165~mm, the muscle length when stretched to the maximum is 360~mm. Thus, the maximum strain would be approximately 1.8, which fails to achieve the 2.2-fold extension realized by the artificial muscle designed in this chapter. This confirms the utility of the proposed two-rubber-thread configuration.
	
	\section{Metamorphic Icosahedron: Integration of Artificial Muscles and Pneumatic Cylinders}
	
	\begin{figure*}[t!]
		\begin{center}
			\includegraphics[scale = 1]{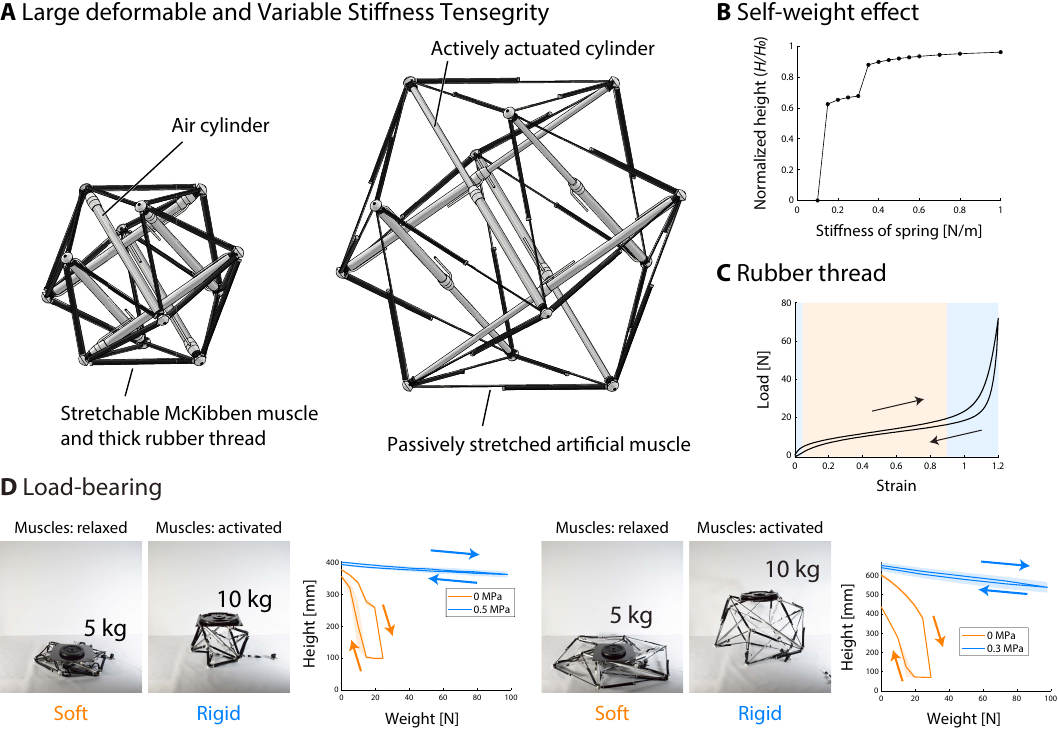}
			\caption{Design and performance evaluation of the metamorphic tensegrity structure. (A) Compact and deployed configurations, comprising pneumatic rods (cylinders) and stretchable cables (artificial muscles). (B) Simulated structural height under self-weight versus tensile member stiffness. (C) Nonlinear load-strain characteristics of rubber threads in parallel with the muscles. (D) Experimental load-bearing validation, demonstrating the transition between soft (relaxed) and rigid (activated) states.}
			\label{tensegrity}
		\end{center}
	\end{figure*}
	
	\subsection{Concept of Deployable Tensegrity}
	A six-bar tensegrity, consisting of 6 rigid bars and 24 cables, has a symmetrical structure. Without an external load, all cables experience the same tensile force, and all bars experience the same compressive force. This allows for uniform design of all components and simplifies the design compared to other structures. Furthermore, its higher degrees of freedom compared to the simplest three-bar tensegrity make it suitable for various deformations. Therefore, we use a six-bar tensegrity in this study.\par
	The proposed metamorphic tensegrity is shown in Fig.~\ref{tensegrity}. Pneumatic cylinders are used for compressive members, and a configuration consisting of an extensible artificial muscle and a thick rubber cord in parallel is utilized for tensile members. As shown in Fig.~\ref{muscle}D, the unpressurized artificial muscle is highly compliant, so the thick rubber thread is used to maintain the tensegrity shape.\par
	As shown in Fig.~\ref{tensegrity}A, the structure must maintain its shape in two states of different scales. The restoring force for maintaining the shape is the tension in the tensile members. The natural length of the rubber threads must be designed so that this restoring force can sustain the tensegrity geometry.\par

	\subsection{Design Using Static Simulations}
	A primary consideration here is the structure's self-weight. A restoring force is needed to prevent collapse under its own weight and to return the structure to its initial shape after being compressed by external forces. The total mass of the robot, including batteries and solenoid valves, was estimated to weigh up to 2.5~kg. If the compliance of the tensile members is excessively high (stiffness too low), the tensegrity will collapse. Conversely, if the compliance is too low, the force required to extend the pneumatic cylinders increases. This extension force depends on the applied pressure and the cylinder's internal diameter. Since standard pneumatic systems operate up to approximately 0.7~MPa, the diameter is determined accordingly. Due to limits on the cylinder output, the stiffness of the tensile members should be as low as possible. Thus, it is desirable to provide the minimum stiffness necessary to support the self-weight.\par
	Simulations were conducted using Grasshopper for Rhino. Deformations were simulated by numerically solving the force balance of 30 actuators (artificial muscles and pneumatic cylinders). Static simulations were performed based on the initial posture of the six-bar tensegrity. The pneumatic cylinders had a contracted length of 400~mm and an extended length of 720~mm.\par
	First, we discuss the degree of stiffness/compliance required to support the self-weight. Assuming the tensile members are linear springs, we consider the effect of stiffness on structural deformation. In the simulation of self-weight collapse, the mass of the tensegrity can be assumed to reside at the vertices. Thus, self-weight was replicated by applying a constant load in the negative z-axis direction to the 12 vertices. Assuming a total mass of 2.5~kg, a force of 2.0~N per vertex was applied. Fig.~\ref{tensegrity}B shows the magnitude of deformation due to self-weight relative to stiffness. All 24 tensile members were assigned the same stiffness, and only the self-weight without artificial muscle activation was considered in Fig.~\ref{tensegrity}B. The height is normalized by the height without self-weight. At a stiffness of 0.1~N/mm, the structure completely collapses. At 0.3~N/mm, it collapses by approximately 40\%. Fig.~\ref{tensegrity}B shows that a stiffness of 0.4~N/mm or higher is required for linear springs to support the self-weight.\par
	However, if linear springs with 0.4~N/mm or more are utilized, deformation by the cylinders becomes challenging. For example, stretching a 0.4~N/mm member from 245~mm (Fig.~\ref{tensegrity}A, left) to 440~mm (Fig.~\ref{tensegrity}A, right) increases the tension by approximately 80~N. At this point, the cylinder cannot extend unless it provides an extension force of approximately 200~N. Thus, linear springs are unsuitable for the large-scale deformation addressed in this study because the required cylinder force increases linearly with the deformation scale.\par
	
	Therefore, we consider using nonlinear springs. The nonlinearity of the rubber thread is shown in Fig.~\ref{tensegrity}C. This rubber thread has high stiffness (low compliance) when initially stretched from its natural length, but becomes highly compliant after approximately 5\% extension. Further extension causes the stiffness to increase again. When using such a nonlinear spring, the self-weight can be supported by utilizing the low-compliance region near zero strain. Once stretched past 5\%, the compliance increases, making cylinder extension easier. In this study, we utilize rubber threads with these characteristics, which support the self-weight while facilitating cylinder extension more effectively than linear springs. Furthermore, the low-compliance region reached upon further stretching can be utilized to increase structural stiffness.\par
	The key to returning from a collapsed state to the initial posture is the return stiffness in the hysteresis of the rubber thread's load-displacement diagram. The rubber thread characteristics in Fig.~\ref{tensegrity}C were achieved by combining one 3~mm diameter cord and one 4~mm diameter cord, resulting in a return stiffness of approximately 0.4~N/mm. In a tensegrity using this rubber, the force required to extend the cylinders to 720~mm without muscle activation was approximately 120~N. Based on this, the cylinder inner diameter was set to 18~mm to generate 120~N at 0.5~MPa.\par
	The actuators, consisting of extensible artificial muscles and thick rubber threads in parallel, exhibit strong nonlinearity between length and load. Additionally, the spring characteristics of the artificial muscles differ significantly depending on whether pressure is applied. These measured characteristics were utilized to model the muscles in the simulation. We switched between two types of nonlinear springs to replicate the pressurized and unpressurized states. Specifically, for the unpressurized state, the stiffness was modeled as $0$~N/mm for lengths up to $229$~mm, $0.17$~N/mm for lengths between $229$ and $472$~mm, and $2.56$~N/mm for lengths exceeding $472$~mm. In the pressurized state, the stiffness was defined as $0$~N/mm for lengths up to $210$~mm, $3.38$~N/mm from $210$ to $470$~mm, and $5.77$~N/mm for lengths exceeding $470$~mm. Unpressurized cylinders were approximated as linear springs with low compliance at 400~mm length. Pressurized cylinders were treated as members extending with a constant force (127~N at 0.5~MPa). If the simulated length of cylinders exceeded the physical limit of 720~mm, the simulation was re-executed, approximating the cylinders as extremely low-compliance linear springs at 720~mm.\par
	
	\subsection{Fabrication of Tensegrity}
	Pneumatic cylinders were custom-fabricated using aluminum pipes (OD 20~mm, ID 18~mm and OD 16~mm, ID 14~mm) and 3D printed components. The contracted length is 400~mm, and they extend 1.8 times to 720~mm. The mass of each cylinder was approximately 140~g. The artificial muscles and cylinders were connected using washers to fix the knots of the rubber threads. This arrangement allows the structure to withstand loads of approximately 100~N without failure.\par
	To support the self-weight, the rubber threads were configured so that they operate in the low-compliance region near zero strain when the cylinders are at 400~mm. Since the threads would slacken if the pre-stretch were too minimal, the natural length was set to 230~mm to provide a 5\% pre-stretch.
	
	\begin{figure*}[t!]
		\begin{center}
			\includegraphics[scale = 1]{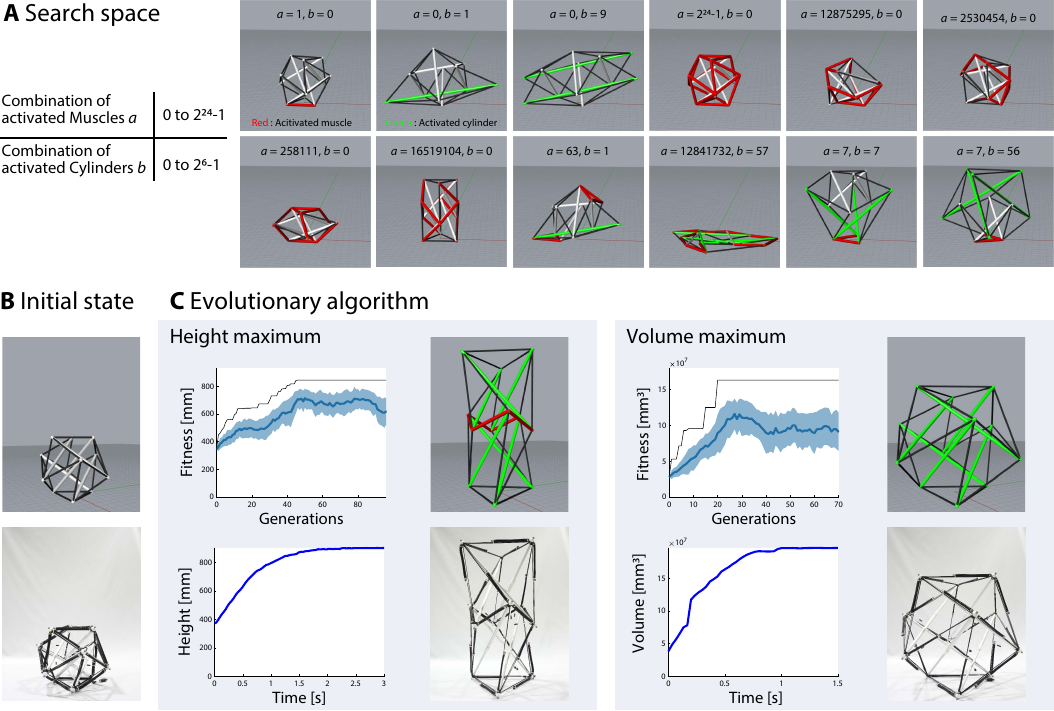}
			\caption{Evolutionary optimization of actuator activation patterns.(A) Search space defined by the binary combinations of 24 artificial muscles $a$ and 6 pneumatic rods $b$. The EA explores the optimal set of active members to achieve specific target geometries.(B) Initial unactuated state in simulation and the physical prototype.(C) Optimization results for maximizing structural height (left) and internal volume (right). Upper graphs show the fitness convergence of the actuator combinations; lower graphs illustrate the experimental time response of the optimized patterns.}
			\label{EA}
		\end{center}
	\end{figure*}
	
	\subsection{Stiffness Variation of the Tensegrity}
	The proposed artificial muscles can be driven at any length, and applying pressure alters their stiffness. When the cylinders and muscles are inactive and the tensegrity is in its compact state, the structure is highly compliant. From this state, applying pressure to the muscles increases structural stiffness (decreases compliance) while maintaining the shape. Fig.~\ref{tensegrity}D (left) compares the compliance. Without muscle activation, the structure fully collapsed under a 25~N load (though not to zero height due to the cylinder volume). When 0.5~MPa was applied to the muscles, the structure did not collapse even under a 10~kg weight (approx. 100~N).\par
	Even in the substantial, deployed state, stiffness can be increased by driving the muscles. However, in this state, the rubber thread of the composite thread (inserted between the sleeve and the rubber tube) is extended outside the sleeve. The breaking strength of this thread is approximately 100~N, so the applied pressure was limited to 0.3~MPa. Without pressure, the large structure collapsed under 30~N. With 0.3~MPa, it did not fully collapse even at 100~N.\par
	Since the muscles allow stiffness variation at any length, driving them after deformation via cylinders or other muscles allows increasing stiffness without significantly altering the structural form.
	\section{Model and control}
	\label{modelcontrol}
	\subsection{Drive Optimization Using EA}
	The tensegrity consists of 6 cylinders and 24 artificial muscles. To understand its characteristics, we used an Evolutionary Algorithm (EA) to search for the combination of actuators required to achieve specific deformations. Optimization was performed within Grasshopper. There are $2^{30}$ possible combinations for the 30 actuators. Fig.~\ref{EA} shows several examples. Here, the muscle combination is represented by variable $a$ (a 24-digit binary converted to decimal), and the cylinder combination by $b$. For example, $a=1$ means only the first muscle is driven, resulting in the deformation shown in the top left of Fig.~\ref{EA}.\par
	The EA search range for $a$ was 0 to $2^{24}-1$ and for $b$ was 0 to $2^6-1$. We show two optimization examples: maximizing structural height and maximizing volume. The population in the evolutionary algorithm was set to 50. The optimization process was terminated if the optimal solution remained unchanged for 50 consecutive generations.\par
	Height was defined as the distance between the centroids of the top and bottom triangles. The optimized drive method for height is shown in Fig.~\ref{EA}C (left). The fitness function stabilized after 46 generations. In these plots, the blue line represents the mean fitness, the shaded area (cloud) denotes the standard deviation, and the black line indicates the maximum fitness achieved up to that generation. The actual deformation matched the simulation well. We also show the time response upon pressurization.\par
	Volume of a tensegrity was calculated as the volume of an icosahedron. The relationship between generation and fitness is shown; a solution was found after 20 generations. Maximum volume was achieved by extending all pneumatic cylinders.\par
	Using this EA, it is possible to search for optimal actuator combinations for any desired deformation or robot task.
	
	\section{Validation experiment I: shape morphing and locomotion of single metamorphic module}
	
	\begin{figure*}[t!]
		\begin{center}
			\includegraphics[scale = 1]{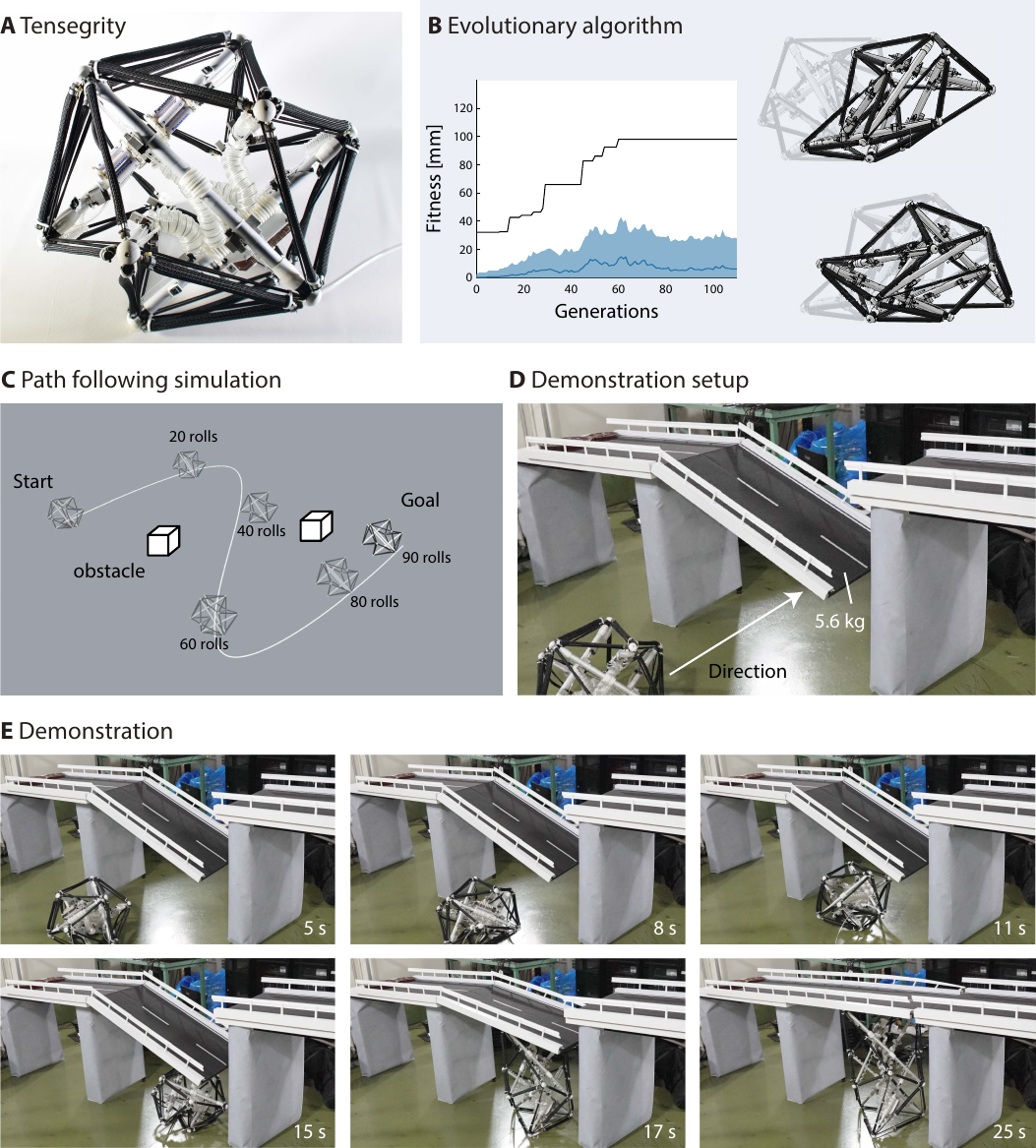}
			\caption{Validation experiment I: Autonomous rolling and bridge-support demonstration. (A) The metamorphic tensegrity robot, fully integrated with batteries, solenoid valves, and sensors for autonomous operation.
			(B) Evolutionary optimization of rolling actuation patterns, showing fitness convergence and simulated deformation.
			(C) Path-following simulation used to derive the optimal rolling sequence toward the target area.
			(D) Experimental setup representing a collapsed bridge with a 5.6~kg plate.
			(E) Time-lapse of the demonstration: the robot navigates via optimized rolling patterns, identifies the bridge structure, and deploys to provide stable structural support.}
			\label{rolling}
		\end{center}
	\end{figure*}
	
	\subsection{Supporting a Crumbling Bridge with Tensegrity}
	We discuss a tensegrity robot for supporting a crumbling bridge. First, the robot rolls toward the underside of the bridge. Once underneath, it deploys to provide structural support.\par
	This robot requires both rolling and deployment capabilities. We optimized the drive methods for these using EA to realize a sequence of rolling and expansion.
	
	\subsubsection{Drive Optimization via Simulation}
	We previously demonstrated a simple rolling motion using artificial muscles in \cite{stretchable_muscle}. However, for the robot configuration in this study, preliminary experiments indicated that certain faces could not transition due to weight imbalance. Thus, we utilized an evolutionary algorithm to find the most effective rolling method.\par
	In this study, the robot rolls such that a face consisting of three tensile members always contacts the floor. The critical factor for rolling is the center of gravity (CoG). The tensegrity contacts the floor at three points; rolling is most likely when the distance from the support triangle to the CoG's floor projection is maximized. We optimized the muscle combinations to maximize this distance using EA. To prevent unintended rolling into other faces, we ensured the robot was stable on the target transition face and unstable on adjacent faces. An initial gene based on the contraction-based rolling in \cite{stretchable_muscle} was provided. The population was 100. Consequently, the simulation determined that the distance between the CoG and the support polygon could be maximized by achieving the deformation shown in Fig.~\ref{rolling}B. \par
	The rolling locomotion utilized in this study is based on this optimized movement generated by the EA. By repeating this rolling motion, the robot can move. We simulated the drive signals along a follow-line using Grasshopper to automatically generate paths, such as avoiding obstacles. From any state, the robot can roll in three directions. We calculated which direction to roll at each step. In Grasshopper, the robot selects the face among the three available options that is closest to the target line. Repeating this generates the route. The resulting time-series drive patterns can be exported directly to an Arduino.\par
	For deployment, the robot supports the bridge through height changes; thus, substantial height variations are desirable. For this purpose, we employed the deformation pattern optimized for maximum height described in Section~\ref{modelcontrol}.\par
	
	\subsubsection{Rolling Robot Design}
	An Arduino Mega was utilized to control the robot, with an IMU for orientation. Twenty-four solenoid valves were used for the muscles, and two for the cylinders (one for extension, one for contraction). All six cylinders were extended simultaneously. Eight distance sensors were mounted to detect overhead obstacles. Power was supplied by 12~AA batteries (two parallel sets of six in series), providing approximately 9V, boosted to 24V via a DC-DC converter to drive the valves. The total weight was 2.2~kg.\par
	
	\subsubsection{Demonstration}
	The experimental setup and demonstration results are illustrated in Fig.~\ref{rolling}E. Each bridge plate used in this experiment weighs approximately 5.6~kg. The bridge environment was simulated using a customized platform consisting of elevated surfaces and wooden planks. To mimic a partially collapsed state, the section representing the crumbling part was suspended by a tether line.\par 
	The robot navigated toward the target area using actuation patterns derived from a simulation designed to follow a straight-line path toward the goal. For these rolling maneuvers, a pneumatic pressure of 0.5~MPa was applied to activate 17 artificial muscles. The completion of each rolling step was confirmed via the IMU, after which the pneumatic pressure was exhausted to restore the robot's initial geometry before initiating the subsequent roll.\par 
	The IMU was also utilized to monitor the robot's orientation and identify the upward-facing distance sensor. Upon detecting the overhead bridge structure, the system automatically triggered the deployment sequence. In this phase, 6 artificial muscles and 6 pneumatic cylinders were activated simultaneously at 0.5~MPa. The robot successfully reached the designated area and provided stable structural support for the simulated bridge.
	
	\section{Validation experiment II: shape morphing and locomotion of metamorphic chain}
	
	\begin{figure*}[t!]
		\begin{center}
			\includegraphics[scale = 1]{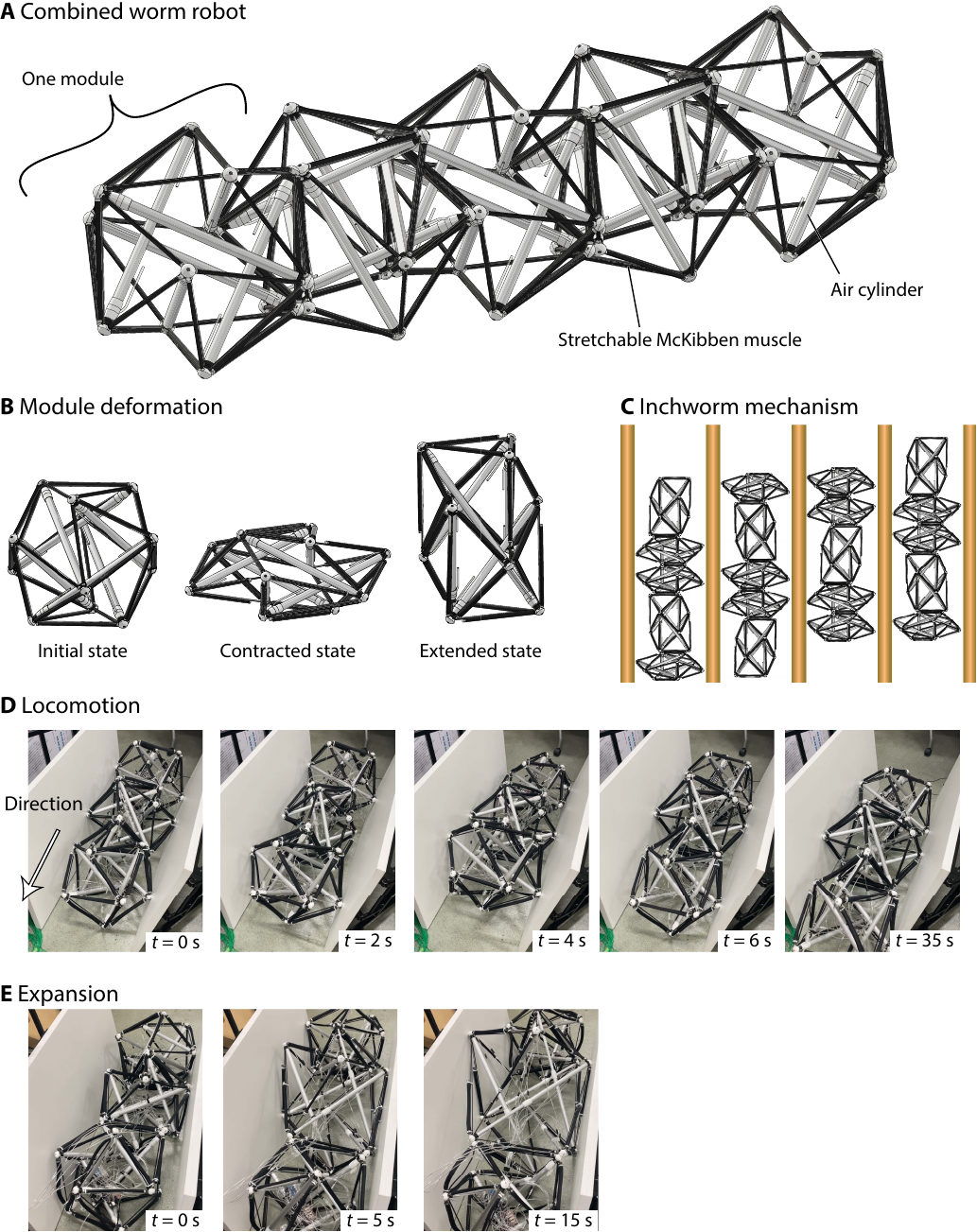}
			\caption{Validation experiment II: Locomotion and adaptive deployment of the metamorphic chain robot.
			(A) Overview of the worm-like robot architecture, composed of three interconnected tensegrity modules.
			(B) Deformations of an individual module by artificial muscles: initial state, contracted state, and extended state.
			(C) Schematic representation of the inchworm locomotion gait, utilizing sequential contraction and extension.
			(D) Experimental demonstration of the robot traversing a narrow corridor with an actuation interval of 2.5~s per step.
			(E) Selective deployment of the central module to provide structural reinforcement within the confined environment.}
			\label{inchworm}
		\end{center}
	\end{figure*}
	
	\subsection{Exploratory Inchworm Robot Using Tensegrity Modules}
	We describe an inchworm-type mobile robot using morphing tensegrity modules (Fig.~\ref{inchworm}A). Multiple tensegrity modules can be interconnected by tying three vertices of each module, establishing the worm-like robot shown in Fig.~\ref{inchworm}A.\par
	Simulations confirmed that the tensegrity could achieve the same contraction and extension deformations as the patterns shown in \cite{ryota1} (Fig.~\ref{inchworm}B). Each module can extend in the direction of travel or perpendicular to it (to grip walls). By combining these, inchworm propulsion is possible (Fig.~\ref{inchworm}C). Propagating the extension deformation from front to back enables forward motion \cite{ryota1}.\par
	However, when transitioning from contraction to extension, the robot must pass through the initial state. This is because the contraction length when driving from a pre-stretched state differs from that of the initial length. Therefore, the pneumatic pressure in the artificial muscles was exhausted once to reset the system before transitioning from the contracted state to the extended state.\par
	
	\subsubsection{Robot Design}
	In this research, three modules were connected to construct a worm-like robot. An Arduino Mega controlled three tensegrity modules.Each module was equipped with two solenoid valves: one to control the artificial muscles for contracting the structure and the other for the artificial muscles for extending the structure. Additionally, a separate solenoid valve was assigned for the expansion of the pneumatic cylinders. A total of 7~valves were driven using the system described in Section~IV-A. Adjacent modules were secured by tying three corresponding vertices of the tensegrity structures with threads.\par
	
	\subsubsection{Demonstration}
	The actuation interval for each locomotion step was set to 2.5 seconds, and the resulting gait sequence is illustrated in Fig. 5D. Since each module can independently deploy via the pneumatic rods, the robot is capable of navigating into confined spaces and subsequently expanding to provide structural reinforcement. Fig. 5E demonstrates the system's appearance during the deployment of a single central module.\par 
	Beyond physical support, this metamorphic capability suggests a potential for advanced environmental sensing. Owing to the inherent compliance of the tensegrity structure, the robot's overall geometry is passively determined by the physical constraints of its surroundings. By determining the resulting lengths of the artificial muscles (cables) in this conformed state, the specific configuration of the entire structure can be identified, which inherently facilitates the estimation of the surrounding geometry. While active shape recognition is not implemented in the current study, the structural characteristics of these metamorphic modules provide a robust foundation for such adaptive sensing capabilities \cite{shape_recognition}.
	\section{Conclusion}
	This paper presented a novel metamorphic tensegrity structure that bridges the gap between large scale structural deployment and active stiffness control. By pioneering a newly developed stretchable McKibben muscle with a composite thread configuration, we successfully enabled a structure that maintains its actuation and variable stiffness capabilities across a substantial range of deformation. \par 	
	Our computational framework, powered by evolutionary algorithms, demonstrated the potential to effectively bridge simulation and physical reality, identifying optimal actuation patterns for complex tasks such as autonomous rolling locomotion. The experimental validations, which ranged from a single module bridge support system to multiple module inchworm robots, confirmed that this metamorphic platform can adapt to unpredictable environments, transitioning from a compliant mobile explorer to a stable supportive structure. \par 	
	Future work will focus on integrating autonomous docking mechanisms between individual modules to achieve more complex and effective behaviors. When multiple modules are combined, we will implement drive optimization frameworks, such as evolutionary algorithms or reinforcement learning, to coordinate actuator patterns for enhanced efficiency and stability. Additionally, the system will incorporate autonomous shape recognition while adapting to environmental changes in real time. These advancements will facilitate scaling the system for real world disaster response missions, potentially redefining the role of lightweight structures in architectural and robotic applications.
	
	\section*{Acknowledgment}
	The authors thank Dario Floreano, Jan Petr\v{s}, Alexander Dittrich, and Fuda van Diggelen for their valuable comments and insightful discussions, Hiroyuki Nabae, Hiroto Kodama, Daiki Ishii, and Dai Kurihara for their help with the experiments.

	\appendices
	\begin{figure*}[b!]
		\begin{center}
			\includegraphics[scale = 1]{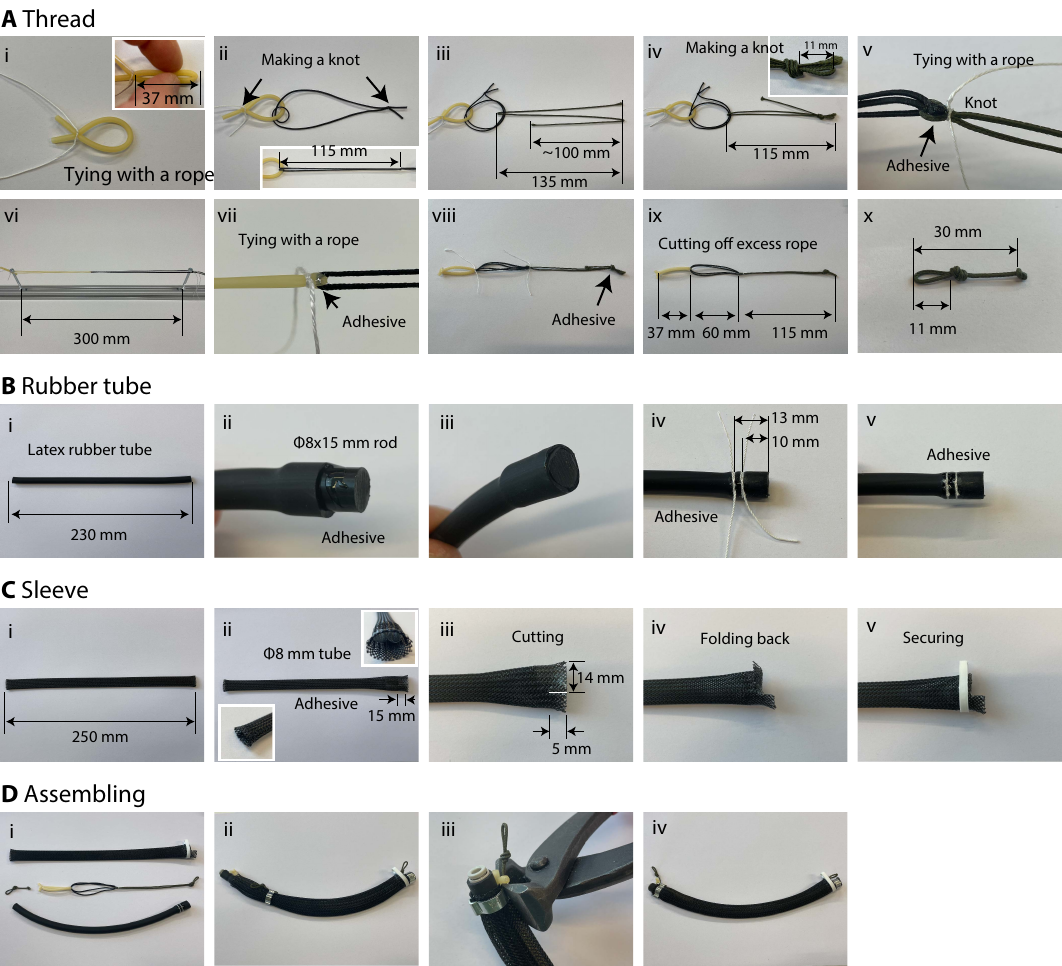}
			\caption{Fabrication procedure of the stretchable McKibben muscle. (A) Assembly of the composite thread, illustrating the sequential knotting and bonding of rubber and inextensible sections to ensure reliable force transmission.
			(B) Preparation of the rubber tube, including the insertion of end plugs and sealing with adhesives.
			(C) Modification of the braided sleeve through cutting, folding, and securing the ends to prevent fraying.
			(D) Final integration of the composite thread, rubber tube, and sleeve into the functional artificial muscle.}
			\label{muscle_fab}
		\end{center}
	\end{figure*}
	
	\section{Fabrication Method for Artificial Muscles}
	The fabrication method is as follows. The hyper stretchable rubber (Fig.~\ref{muscle_fab}A.i) utilized natural rubber tubes (OD 3.2~mm, ID 1.8~mm, KOKUGO Co., Ltd). First, the tube was tied with thread to form a 37~mm loop, resulting in a 35~mm usable length. Next, as shown in Fig.~\ref{muscle_fab}A.ii, the rubber thread was looped through the hyper stretchable rubber loop. The rubber thread was adjusted to 115~mm, which later becomes 60~mm. Army rope was used as the inextensible thread (Fig.~\ref{muscle_fab}A.iv), with a knot tied at 115~mm. The rope and rubber were tied and bonded with adhesive (LOCTITE 401), keeping the knot as small as possible. Finally, the rubber tube and rubber thread were joined. As shown in Fig.~\ref{muscle_fab}A.vii, the knot was covered by the natural rubber and fixed with adhesive to prevent friction with the sleeve. Adhesive was applied only to the thread to avoid damaging the natural rubber's durability.
	For the internal rubber tube, a natural rubber tube (OD 8.4~mm, ID 6~mm) with a length of 230~mm was used. A plastic rod (OD 8~mm, 15~mm length) was inserted into one end and fixed with LOCTITE 401. Unlike standard muscles, the thread must exit the sleeve, which risks the tube protruding and bursting. To prevent this, the tube was tied near the end (Fig.~\ref{muscle_fab}B.iv) to prevent expansion and fixed with adhesive. The sleeve length was 250~mm, with ends reinforced by folding and fixing with 3D-printed parts (Fig.~\ref{muscle_fab}C.iv) to prevent abrasion from the thread. The thread, tube, and sleeve were then combined using crimp ferrules (Fig.~\ref{muscle_fab}D).	
\end{document}